\documentclass{article}
\usepackage{fix-cm,microtype,graphicx,booktabs,algorithm,algorithmic}
\usepackage{hyperref}
\usepackage{enumitem}
\setlist[itemize]{leftmargin=1.25em,itemsep=2pt,topsep=3pt,parsep=0pt}

\usepackage[preprint]{icml2027}
\usepackage{amsmath,amssymb,amsthm}
\usepackage{tikz,multirow,colortbl}
\definecolor{HTblue}{HTML}{DBDFF3}
\newcommand{\gain}[1]{\makebox[26pt][l]{\ensuremath{{}_{#1}}}}
\usetikzlibrary{plotmarks,arrows.meta,decorations.pathreplacing}
\usepackage[capitalize,noabbrev]{cleveref}
\newtheorem{corollary}{Corollary}
\crefname{corollary}{Corollary}{Corollaries}
\newtheorem{theorem}{Theorem}
\crefname{theorem}{Theorem}{Theorems}
\newtheorem{proposition}{Proposition}
\crefname{proposition}{Proposition}{Propositions}
\newcommand{\A}{\hat A}
\newcommand{\old}{\pi_{\theta_{\mathrm{old}}}}
\newcommand{\E}{\mathbb E}
\definecolor{win}{HTML}{158048}
\definecolor{lose}{HTML}{BC3327}
\definecolor{nav}{HTML}{304E73}

\definecolor{ink}{HTML}{202B37}
\definecolor{accent}{HTML}{28605F}
\definecolor{linegray}{HTML}{79838A}
\tikzset{
paper/.style={x=1pt,y=-1pt,text=ink,color=ink,font=\fontsize{9.5}{10.5}\selectfont,inner sep=0pt,line cap=round,line join=round,line width=.82pt},
head/.style={anchor=west,font=\fontsize{10}{11}\selectfont\bfseries},
ruleht/.style={draw=linegray,line width=.45pt},
arr/.style={-{Stealth[length=4pt]},line width=.7pt},
retry/.style={dash pattern=on 2.6pt off 2pt},
guided/.style={draw=accent,line width=1pt},
pt/.style={circle,fill=ink,minimum size=3.9pt},
tip/.style={circle,fill=accent,minimum size=4pt},
site/.style={draw=ink,rounded corners=1pt,minimum size=14pt,line width=.7pt},
lefttxt/.style={anchor=west},righttxt/.style={anchor=east}}

\icmltitlerunning{HintTrees \quad | \quad Pre-release}
\begin{document}
\twocolumn[
\icmltitle{HintTrees: Counterfactual Credit Assignment for\texorpdfstring{\\}{ }Self-Guided Agent Reinforcement Learning}
\begin{icmlauthorlist}
\icmlauthor{Zhihui Chen}{}
\end{icmlauthorlist}
\icmlkeywords{agent reinforcement learning, credit assignment, self-guidance}
\vskip 0.22in
]
\makeatletter\global\icml@noticeprintedtrue\makeatother
\begin{abstract}
Language agents trained with reinforcement learning can learn from failure by revisiting an unsuccessful trajectory and retrying from an intermediate state with guidance. Assigning credit to such guidance is difficult: success after an intervention conflates the effect of the hint with the agent's probability of recovering unaided, so rewarding guided success biases the policy toward states at which it already performs well. We cast self-guidance as a counterfactual credit assignment problem and propose HintTrees. After reviewing its own experience, the agent selects intervention states and generates hints, which together form a guidance tree; an execution tree then evaluates each hint against an unguided continuation from the same state. This construction yields two results. First, the unguided return enters the objective for state selection and serves as a baseline for hint generation. Second, a shared control removes its own contribution to the variance of comparisons among hints, and under a fixed retry budget the mean return of the retries is the minimum-variance control for both decisions among unbiased linear combinations.

\end{abstract}
\section{Introduction}
Reinforcement learning with verifiable rewards enables language agents to improve through repeated interaction with an environment \citep{shao2024deepseekmath,guo2025deepseekr1}. In a multi-turn task, an agent decides which information to acquire, which tools to invoke and how to act on their outputs. A verifier often evaluates only the final result. Assigning credit to a decision then requires estimating its contribution to an outcome that also depends on subsequent actions and observations.

\begin{figure}[t]
\centering
\resizebox{.84\columnwidth}{!}{%
\begin{tikzpicture}[paper]
\node[head] at (0,6){(a) Two interventions on a failed path};
\draw[ruleht] (0,16)--(212,16);
\draw (4,79)--(26,79) (40,79)--(81,79) (95,79)--(139,79);
\foreach \x in {4,16,60,115,139}\node[pt] at (\x,79){};
\node[site] at (33,79){$p_1$};
\node[site] at (88,79){$p_2$};
\node[lefttxt] at (147,79){Original};
\node[righttxt] at (211,79){$0$};

\foreach \x/\i/\a/\b/\v/\u in {33/1/28/48/1/{3/4},88/2/128/108/{3/4}/{1/4}}{
\draw[guided] (\x+7,61+12*\i)--(\x+42,\a)--(139,\a);
\draw[retry] (\x+7,73+4*\i)--(\x+49,\b)--(137,\b);
\node[tip] at (139,\a){};
\draw (139,\b) circle(2pt);
\node[lefttxt,accent] at (147,\a){$V(p_\i,h_{\i 1})$};
\node[lefttxt] at (147,\b){$U(p_\i)$};
\node[righttxt,accent] at (211,\a){$\v$};
\node[righttxt] at (211,\b){$\u$};}
\node[head] at (0,145){(b) Ranking by success and by gain};
\draw[ruleht] (0,155)--(212,155);
\node[lefttxt] at (1,167){Guided success};
\node[lefttxt] at (1,185){Gain $\Delta=V-U$};
\node[righttxt] at (211,167){$p_1\succ p_2$};
\node[righttxt,accent] at (211,185){$p_2\succ p_1$};
\node at (98,167){$1$};\node at (126,167){$>$};\node at (151,167){$3/4$};
\node at (98,185){$1/4$};\node at (126,185){$<$};\node at (151,185){$1/2$};
\end{tikzpicture}}
\caption{\textbf{Guided success and intervention gain.} In this example, guidance at $p_1$ always succeeds. Unaided recovery (dashed) is also more likely there. The gain from guidance is twice as large at $p_2$.}
\label{fig:local}
\end{figure}

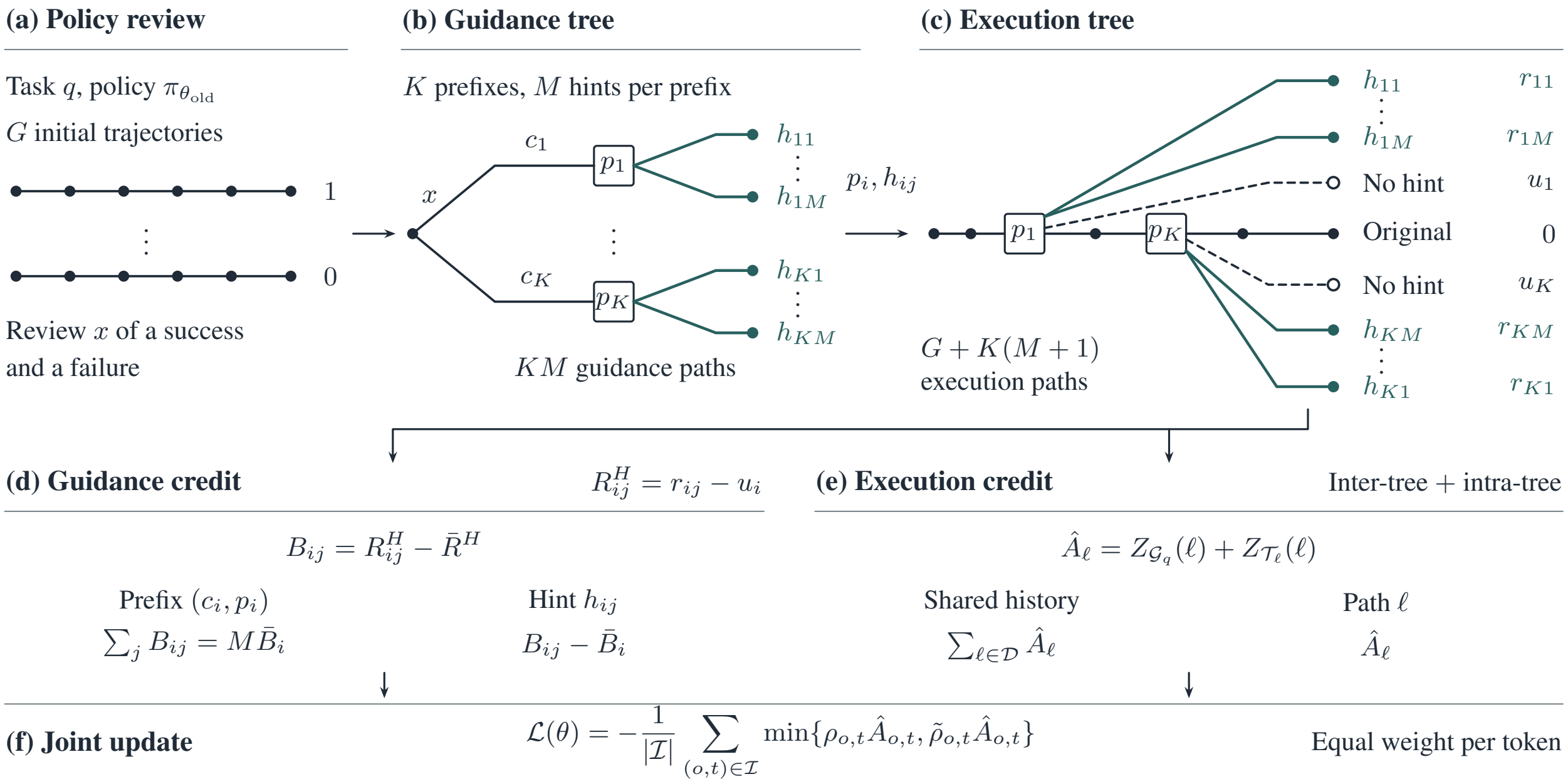
\begin{figure*}[t]
\centering
\resizebox{.96\textwidth}{!}{%
\begin{tikzpicture}[paper]
\node[head] at (0,6){(a) Policy review};
\node[head] at (140,6){(b) Guidance tree};
\node[head] at (323,6){(c) Execution tree};
\foreach \a/\b in {0/121,140/302,323/550}\draw[ruleht] (\a,16)--(\b,16);
\node[lefttxt] at (0,30){Task $q$, policy $\old$};
\node[lefttxt] at (0,46){$G$ initial trajectories};
\foreach \y/\r in {66/1,96/0}{
\draw (4,\y)--(101,\y);
\foreach \x in {4,23,42,61,80,101}\node[pt] at (\x,\y){};
\node at (115,\y){$\r$};}
\node at (50,81){$\vdots$};
\draw[arr] (123,81)--(138,81);
\node[lefttxt] at (0,115){Review $x$ of a success};
\node[lefttxt] at (0,128){and a failure};
\node[lefttxt] at (140,30){$K$ prefixes, $M$ hints per prefix};
\draw (144,81)--(173,57)--(208,57) (144,81)--(173,105)--(208,105);
\node[pt] at (144,81){};
\node at (150,68){$x$};
\node at (215,81){$\vdots$};
\foreach \y/\i in {57/1,105/K}{
\node at (188,\y-8){$c_\i$};
\node[site] at (215,\y){$p_\i$};
\foreach \d/\j in {-11/1,11/M}{
\draw[guided] (222,\y)--(251,\y+\d)--(264,\y+\d);
\node[tip] at (264,\y+\d){};
\node[accent,lefttxt] at (272,\y+\d){$h_{\i\j}$};}
\node at (280,\y-2){$\vdots$};}
\draw[arr] (297,81)--(319,81);
\node at (310,62){$p_i,h_{ij}$};
\node at (219,129){$KM$ guidance paths};
\draw (328,81)--(353,81) (367,81)--(403,81) (417,81)--(469,81);
\foreach \x in {328,341,385,437,469}\node[pt] at (\x,81){};
\node[lefttxt] at (479,81){Original};
\node[righttxt] at (548,81){$0$};
\foreach \x/\i/\s in {360/1/-1,410/K/1}{
\node[site] at (\x,81){$p_\i$};
\foreach \d/\j in {54/1,34/M}{
\draw[guided] (\x+7,81+6*\s)--(449,81+\d*\s)--(469,81+\d*\s);
\node[tip] at (469,81+\d*\s){};
\node[lefttxt,accent] at (479,81+\d*\s){$h_{\i\j}$};
\node[righttxt,accent] at (548,81+\d*\s){$r_{\i\j}$};}
\node at (486,79+44*\s){$\vdots$};
\draw[retry] (\x+7,81+2*\s)--(446,81+18*\s)--(467,81+18*\s);
\draw (469,81+18*\s) circle(2pt);
\node[lefttxt] at (479,81+18*\s){No hint};
\node[righttxt] at (548,81+18*\s){$u_\i$};}
\node[lefttxt] at (323,122){$G+K(M+1)$};
\node[lefttxt] at (323,134){execution paths};
\draw[arr] (460,143)--(460,150)--(137,150)--(137,162);
\draw[arr] (411,150)--(411,162);
\node[head] at (0,169){(d) Guidance credit};
\node[righttxt] at (268,169){$R^H_{ij}=r_{ij}-u_i$};
\node[head] at (286,169){(e) Execution credit};
\node[righttxt] at (550,169){Inter-tree $+$ intra-tree};
\foreach \a/\b in {0/268,286/550}\draw[ruleht] (\a,179)--(\b,179);
\node at (134,192){$B_{ij}=R^H_{ij}-\bar R^H$};
\node at (418,192){$\A_\ell=Z_{\mathcal G_q}(\ell)+Z_{\mathcal T_\ell}(\ell)$};
\node at (67,211){Prefix $(c_i,p_i)$};
\node at (201,211){Hint $h_{ij}$};
\node at (67,226){$\sum_j B_{ij}=M\bar B_i$};
\node at (201,226){$B_{ij}-\bar B_i$};
\node at (352,211){Shared history};
\node at (484,211){Path $\ell$};
\node at (352,226){$\sum_{\ell\in\mathcal D}\A_\ell$};
\node at (484,226){$\A_\ell$};
\foreach \x in {134,418}\draw[arr] (\x,236)--(\x,245);
\draw[ruleht] (0,247)--(550,247);
\node[head] at (0,261){(f) Joint update};
\node at (274,261){$\displaystyle\mathcal L(\theta)=-\frac{1}{|\mathcal I|}\sum_{(o,t)\in\mathcal I}\min\{\rho_{o,t}\A_{o,t},\tilde\rho_{o,t}\A_{o,t}\}$};
\node[righttxt] at (550,261){Equal weight per token};
\end{tikzpicture}}
\caption{\textbf{HintTrees.} The same policy proposes interventions and executes them from restored states. Each dashed retry supplies a common control for the hints at $p_i$ and an additional execution path. Shared prefixes accumulate the indicated sums at the sampling policy. The joint update clips each token occurrence separately.}
\label{fig:overview}
\end{figure*}

Credit assignment also affects the distribution of experience available for learning. The policy determines which states the agent visits and which alternatives it explores at those states. In a task with few successful executions, a large fraction of the available experience consists of failed attempts. Some of these attempts may contain long sequences of useful actions. Under binary outcome supervision, group relative policy optimization (GRPO) assigns the same advantage to every failed trajectory in the group \citep{shao2024deepseekmath}. The terminal rewards alone give little indication of which parts of these trajectories merit further exploration.

Prior work exploits successful solutions to guide subsequent attempts \citep{qu2026pope,hipo2026}. Tree-based methods sample several continuations of an intermediate state and use their returns to evaluate the actions along a common history \citep{treerl2025,treeppo2025,ji2026treegrpo}. Together they suggest a way for an agent to direct its own exploration. By comparing its successful and failed attempts, the agent can identify a decision to revisit and propose information that might affect the continuation.

The choice of where to intervene depends on the objective used to evaluate guidance. A policy rewarded for success after an intervention has an incentive to select states from which the agent can readily recover. The improvement attributable to guidance, however, depends on the probability of success under both guided and unguided execution. As \cref{fig:local} illustrates, these criteria can rank two interventions in opposite orders.

Counterfactual credit assignment relates the return following a decision to the return under an alternative action \citep{mesnard2021cca}. The information available for this comparison depends on when the decision is made. For an action in the original execution, the subsequent trajectory is an outcome of that action. For a policy deciding how to revise the execution, the entire trajectory is available before it acts. The agent can therefore use both histories to decide how to intervene. Reusing the original outcome to evaluate that decision introduces a selection bias. The trajectory was selected for failure, so its observed reward is zero even at states from which an independent continuation would often succeed.

We introduce \textbf{HintTrees}, a method for learning execution and self-guidance from two coupled trajectory trees (\cref{fig:overview}). In the guidance tree, the policy reviews two executions of the same task with different outcomes. It generates a rationale and selects a position in the failure. Alternative hints continue this shared prefix. In the execution tree, the agent resumes from the selected state with each hint and once without guidance. The resulting difference in returns estimates the incremental value of the intervention under the current executor.

The role of the unguided continuation depends on the decision being evaluated. Its expected return varies with the position, so subtracting it changes the objective for the policy that selects the position. Conditional on the reasoning prefix and position, a fresh retry is independent of the sampled hint. We use this property to derive a common advantage for guidance trajectories and to isolate the part attributable to hint content. Sharing a retry eliminates its noise from comparisons among sibling hints. Its uncertainty persists in the estimated gain of the prefix, for which additional independent retries can be informative.

The execution policy also learns from the control. A successful unguided retry contributes positive evidence for the actions that preceded it and reduces the estimated gain from intervening there. The policy update averages over all action tokens from both trees, including each retained occurrence of a shared action. Over successive iterations, the executor determines which trajectories are available for review, and the guidance policy determines which continuations enter training. This dependence gives rise to the \emph{co-evolution of execution and self-guidance}.

Our contributions are as follows.
\begin{itemize}
\item We formulate self-guidance as the choice of an intervention under a state-dependent recovery probability and derive a policy gradient for its expected gain.
\item We introduce two coupled trees for estimating this gradient and assigning credit to execution. We characterize the effects of shared controls and group centering on the guidance estimates.
\item We show that sharing the mean of a fixed set of retries minimizes the control variance of both guidance estimates among unbiased linear combinations of these retries.
\end{itemize}

\section{Preliminaries}
\label{sec:prelim}
\subsection{Multi-turn agentic RL}
For task $q$, an agent samples actions from $\pi_\theta$ given its interaction history. Each tool call yields an observation that becomes part of the history. A verifier assigns a terminal reward $r\in\{0,1\}$ on submission or exhaustion of the execution budget. The objective at evaluation is the expected reward of the unaided policy.

For each $q$, the sampling policy $\old$ generates $G$ trajectories $o_1,\ldots,o_G$. Under outcome supervision, GRPO assigns every action token of trajectory $\ell$ the same standardized return \citep{shao2024deepseekmath}. For any group $\mathcal G$ of paths, write
\begin{equation}
 Z_{\mathcal G}(\ell)=
 \frac{r_\ell-\operatorname{mean}_{j\in\mathcal G}r_j}
 {\operatorname{std}_{j\in\mathcal G}r_j+\varepsilon}.
 \label{eq:z}
\end{equation}
We take $Z$ to be zero for a singleton. A tree supplies additional groups of paths with common histories.

\subsection{Counterfactual credit assignment in RL}
\label{sec:cca}
\paragraph{Policy gradients and baselines.}
Let $s$ be the information available at a decision, $a$ the action and $S=\nabla_\theta\log\pi_\theta(a\mid s)$ its score. For a terminal reward $r$, the policy gradient contains the term $\E[Sr]$. A baseline $f(s,\Phi)$ may use additional information $\Phi$ if its product with the score has zero expectation. In particular, for $a\perp\!\!\!\perp\Phi\mid s$,
\begin{equation}
 \E[S\,f(s,\Phi)\mid s]
 =\E[S\mid s]\,\E[f(s,\Phi)\mid s]=0.
 \label{eq:baseline}
\end{equation}
Differentiating $\sum_a\pi_\theta(a\mid s)=1$ gives $\E[S\mid s]=0$. We assume differentiability, fixed support and integrable scores throughout.

\citet{mesnard2021cca} use this condition to construct a baseline from information observed after the action. Writing $V_\Phi=\E[r\mid s,\Phi]$ and $V_s=\E[r\mid s]$, the law of total variance gives
\[
 \E[(r-V_s)^2-(r-V_\Phi)^2\mid s]
 =\operatorname{Var}(V_\Phi\mid s).
\]
This comparison concerns exact conditional values. In a branching environment, an alternative action can also be evaluated by restoring the state and sampling a new continuation. A sampled return introduces its own noise. The dependence between branches then determines how much of this noise enters the credit estimate.

\paragraph{The effect of guidance.}
Fix a review $x$ consisting of a task, a success and a failure. A guidance action begins with a rationale $c$ and a position $p$ in the failure, followed by a hint $h$. The position identifies both the execution history and the environment snapshot. Let $V(p,h)$ denote the expected reward of a frozen executor resumed with $h$ and $U(p)$ its expected reward resumed unaided. Both use the same budget and verifier. We suppress $x$ in the notation and define
\begin{equation}
 \Delta(p,h)=V(p,h)-U(p),\qquad
 J_H(\theta)=\E_{\pi_\theta}[\Delta(p,h)].
 \label{eq:delta}
\end{equation}
The expectation in $J_H$ is over the guidance policy. The two values in $\Delta$ average over fresh execution randomness, including subsequent tool interactions. Thus $\Delta$ is a conditional average effect at a restored state \citep[Appendix~G]{mesnard2021cca}. It includes the cost of the hint under the common token budget.

\paragraph{Decision-dependent baselines.}
Write $S_p$ for the score of the joint prefix $(c,p)$ given $x$ and $S_h$ for the score of $h$ given $(x,c,p)$. Each is the sum of its token scores. The distinction between these conditioning sets determines the role of the control.

\begin{proposition}[Gradient of self-guidance]\label{prop:objective}
For a fixed review and executor, the gradient of expected gain is
\begin{equation}
 \nabla_\theta J_H=
 \E[S_p\Delta(p,h)]+\E[S_h V(p,h)].
 \label{eq:objective}
\end{equation}
\end{proposition}
\begin{proof}
The joint score is $S_p+S_h$ by the autoregressive factorization. Multiplying by $\Delta$ and taking expectations gives the gradient. Conditional on $(x,c,p)$, $U(p)$ is fixed and $S_h$ has mean zero. Thus $\E[S_h U(p)]=0$.
\end{proof}

For the prefix, $\E[S_p U(p)]$ is the gradient of the expected unaided recovery probability under the distribution of selected positions. Training on guided success alone adds this term to \cref{eq:objective}. A constant recovery probability is sufficient for the two gradients to coincide.

\section{HintTrees}
\label{sec:method}
\Cref{fig:overview,alg:train} describe one training iteration. Each guidance leaf specifies an intervention. Its execution supplies a terminal reward to both trees.

\subsection{Constructing the two trees}\label{sec:branch}
\paragraph{Trajectory selection.}
Expansion requires a success count in $[1,b]$, where $b<G$, and a failure with a prescribed minimum number of restorable states. We draw one success and one eligible failure uniformly from their respective sets. The policy reviews the task, both trajectories and the candidate positions before tool calls in the failure.

\paragraph{Guidance tree.}
The policy samples $K$ independent prefixes, each comprising a chain of thought (CoT) $c_i$ and a position $p_i$. It continues each exact token prefix $M$ times to obtain trajectories $(c_i,p_i,h_{ij})$. The model generates every hint before observing any branch outcome. Different rationales may select the same state. We retain their distinct prefixes because each rationale conditions the distribution of hints.

\begin{algorithm}[t]
\caption{HintTrees with shared guidance prefixes}
\label{alg:train}
\small
\begin{algorithmic}[1]
\REQUIRE Tasks, policy $\pi_\theta$, group size $G$, threshold $b$, $K$ prefixes and $M$ hints per prefix.
\STATE Freeze $\old\gets\pi_\theta$ for the sampling iteration.
\FOR{each task $q$}
 \STATE Sample and verify $G$ paths from $\old$.
 \IF{$1\leq\sum_{\ell=1}^G r_\ell\leq b$ and a failure is eligible}
  \STATE Review one success and one eligible failure.
  \FOR{$i=1,\ldots,K$}
   \STATE Generate reasoning $c_i$ and position $p_i$.
   \STATE Sample $M$ hints from the same prefix $(c_i,p_i)$.
  \ENDFOR
  \FOR{$i=1,\ldots,K$}
   \STATE Restore the execution state at $p_i$ for each branch.
   \STATE Collect rewards $u_i$ without a hint and $r_{ij}$ with each hint $h_{ij}$.
   \STATE Add all $M+1$ paths to the original failure tree.
   \STATE Assign $R^H_{ij}\gets r_{ij}-u_i$ to each guidance leaf.
  \ENDFOR
  \STATE Center all $KM$ rewards to obtain $B_{ij}$.
  \STATE Set $\bar B_i\gets M^{-1}\sum_j B_{ij}$ for each prefix.
  \STATE Retain all guidance paths with their prefix copies.
 \ENDIF
 \STATE Assign token advantages on both trees by \cref{eq:agent}.
\ENDFOR
\STATE Pool valid action tokens across all tasks and both trees.
\STATE Clip each token separately and minimize \cref{eq:loss}.
\end{algorithmic}
\end{algorithm}
\paragraph{Execution tree.}
For each prefix $i$, we restore the execution history and environment immediately before the selected call. Only the hint text passes from the review to the executor. The restored history excludes the original tool call and its observation. We sample one continuation per hint and one unguided retry, each from a separate copy of the snapshot. Each branch generates its own tool call under the same total budget and verifier.

The $KM$ guided continuations and $K$ controls augment the original failure. Retaining all initial paths yields $|\mathcal G_q|=G+K(M+1)$ execution paths.

\subsection{Estimating the effect of guidance}
\label{sec:hint}
At prefix $i$ let $r_{ij}$ be the reward under $h_{ij}$ and $u_i$ the reward of a fresh retry. All siblings share $u_i$. For each guidance trajectory we compute
\begin{equation}
 R^H_{ij}=r_{ij}-u_i,\qquad
 B_{ij}=R^H_{ij}-\bar R^H,
 \label{eq:gain}
\end{equation}
where $\bar R^H$ averages the $KM$ matched returns. We center these returns in their original reward units.

\paragraph{Selection bias.}
Conditional on the review and the sampled interventions, each branch has the prescribed marginal distribution. Hence $\E[R^H_{ij}]=\Delta(p_i,h_{ij})$. The original reward is zero by selection. Substituting it for $u_i$ increases the expectation by $U(p_i)$, exactly the term that distinguishes the two objectives in \cref{prop:objective}.

\paragraph{Credit within a prefix.}
Write $\bar B_i$ and $\bar r_i$ for averages over the $M$ hints at prefix $i$. By \cref{eq:gain},
\begin{equation}
 B_{ij}=
 \underbrace{\bar B_i}_{\text{prefix}}+
 \underbrace{(r_{ij}-\bar r_i)}_{\text{content}}.
 \label{eq:pos}
\end{equation}
The residual $B_{ij}-\bar B_i$ has zero mean among siblings. This condition uniquely determines the prefix term by averaging over $j$.

\paragraph{Variance due to the control.}
A retry supplies information about the state and introduces sampling noise. The same retry can serve as the control for all $M$ hints. We compare this allocation to drawing a separate retry for each hint.

\begin{theorem}[Shared controls]\label{thm:variance}
Condition on the review, guidance trajectories and guided returns. Draw retries independently of the guided branches with mean $U(p_i)$ and variance $v_i$. Let $\bar R_i^H$ be the mean matched return at prefix $i$ and $C_{ij}=R^H_{ij}-\bar R_i^H$. The conditional means of both quantities are invariant to sharing. Their conditional variances are
\begin{equation}
\begin{array}{lcc}
 &\operatorname{Var}(\bar R_i^H)&\operatorname{Var}(C_{ij})\\
\text{Separate retries}& v_i/M & (1-1/M)v_i\\
\text{Shared retry}&v_i&0 .
\end{array}
\label{eq:variance}
\end{equation}
\end{theorem}
\begin{proof}
For independent controls $u_{ij}$ with sibling mean $\bar u_i$, the residual equals $r_{ij}-\bar r_i-(u_{ij}-\bar u_i)$. The subtracted difference has mean zero and variance $v_i+v_i/M-2v_i/M$. With a shared control the difference vanishes identically. Both controls have expectation $U(p_i)$, with variances $v_i/M$ for $\bar u_i$ and $v_i$ for $u_i$.
\end{proof}

This comparison uses one retry in the shared case and $M$ in the independent case. At a fixed budget, the same set of retries can inform every hint.

\begin{corollary}[Fixed retry budget]\label{cor:fixed}
Given $L$ i.i.d.\ retries of variance $v_i>0$, sharing their mean uniquely minimizes the control variance of the prefix gain and every content residual simultaneously among linear controls with fixed weights summing to one.
\end{corollary}
\begin{proof}
The prefix mean has control variance at least $v_i/L$, attained by uniform average weights. Eliminating control noise in every residual requires identical weights across hints. The two conditions determine the shared average (\cref{app:analysis}).
\end{proof}

\paragraph{Finite groups.}
Each group mean includes the sample whose advantage it estimates. The number of independent draws at each level determines the resulting scale of the expected gradient.

\begin{proposition}[Group centering]\label{prop:decomp}
Let $S_i$ and $S_{ij}$ denote the sampled prefix and hint scores in \cref{prop:objective}. For independent prefix draws, conditionally independent hints and independent continuations given the interventions,
\begin{equation}
\begin{aligned}
\E[S_i B_{ij}]&=\tfrac{K-1}{K}\E[S_i R^H_{ij}],\\
\E[S_{ij}(B_{ij}-\bar B_i)]&=\tfrac{M-1}{M}\E[S_{ij}R^H_{ij}].
\end{aligned}
\label{eq:score}
\end{equation}
\end{proposition}
\begin{proof}
The prefix score has zero mean. Only the $M$ returns sharing prefix $i$ contribute to $\E[S_i\bar R^H]$. By symmetry their contribution is $\E[S_i R^H_{ij}]/K$. Given the prefix, the hint score has mean zero and is independent of the retry and the other hints' returns. Its own return enters the sibling mean with weight $1/M$.
\end{proof}

For $K=M$, both terms in \cref{eq:objective} have a common scale. Applying $B_{ij}$ to the hint tokens would scale their expected score term by $1-1/(KM)$, since $r_{ij}$ enters the review mean once. These results concern the guidance terms before clipping and division by the batch token count.

\begin{table*}[t]
\centering
\caption{\textbf{Pre-release.} Unguided evaluation across five domains. Pass rates and accuracy are percentages. Harvey LAB uses a 100-point rubric. Finance reports the time average of Rank IC for each market. Subscripts compare each method with GRPO for the same model, using relative changes (\%) for scores and absolute differences for Rank IC. Bold indicates the highest score in each block, including ties.}
\label{tab:main}
\small\setlength{\tabcolsep}{2.5pt}\renewcommand{\arraystretch}{1.10}
\resizebox{\textwidth}{!}{\begin{tabular}{c|lcccccccc}
\toprule
\multicolumn{2}{c}{\multirow{3}{*}{\textbf{Method}}}&\multicolumn{3}{c}{\textbf{Software engineering}}&\multicolumn{1}{c}{\textbf{Legal}}&\multicolumn{1}{c}{\textbf{Tax}}&\multicolumn{1}{c}{\textbf{Medical}}&\multicolumn{2}{c}{\textbf{Finance}}\\
\cmidrule(lr){3-5}\cmidrule(lr){6-6}\cmidrule(lr){7-7}\cmidrule(lr){8-8}\cmidrule(lr){9-10}
\multicolumn{2}{c}{} &\multicolumn{2}{c}{SWE-smith} & \multicolumn{1}{c}{SWE-bench Verified} & \multicolumn{1}{c}{Harvey LAB} & \multicolumn{1}{c}{Calculation} & \multicolumn{1}{c}{MedCalcBench} & \multicolumn{1}{c}{CSI 300} & \multicolumn{1}{c}{U.S. equities}\\
\cmidrule(lr){3-4}\cmidrule(lr){5-5}\cmidrule(lr){6-6}\cmidrule(lr){7-7}\cmidrule(lr){8-8}\cmidrule(lr){9-9}\cmidrule(lr){10-10}
\multicolumn{2}{c}{} &\multicolumn{1}{c}{pass@1} &\multicolumn{1}{c}{pass@4}&\multicolumn{1}{c}{pass@1}&\multicolumn{1}{c}{Score}&\multicolumn{1}{c}{Accuracy}&\multicolumn{1}{c}{Accuracy}&\multicolumn{1}{c}{Rank IC}&\multicolumn{1}{c}{Rank IC}\\

\midrule
  &  Base  & \phantom{00.0\gain{}} & \phantom{00.0\gain{}} & \phantom{00.0\gain{}} & \phantom{00.0\gain{}} & \phantom{00.0\gain{}} & \phantom{00.0\gain{}} & \phantom{0.000\gain{}} & \phantom{0.000\gain{}}\\
  &  $+$ GRPO  & \phantom{00.0\gain{}} & \phantom{00.0\gain{}} & \phantom{00.0\gain{}} & \phantom{00.0\gain{}} & \phantom{00.0\gain{}} & \phantom{00.0\gain{}} & \phantom{0.000\gain{}} & \phantom{0.000\gain{}}\\
  &  $+$ DAPO  & \phantom{00.0\gain{}} & \phantom{00.0\gain{}} & \phantom{00.0\gain{}} & \phantom{00.0\gain{}}\makebox[0pt][c]{\color{linegray}\sffamily\bfseries \large PRE-RELEASE \enspace / \enspace RESULTS COMING SOON} & \phantom{00.0\gain{}} & \phantom{00.0\gain{}} & \phantom{0.000\gain{}} & \phantom{0.000\gain{}}\\
  &  $+$ Tree-GRPO  & \phantom{00.0\gain{}} & \phantom{00.0\gain{}} & \phantom{00.0\gain{}} & \phantom{00.0\gain{}} & \phantom{00.0\gain{}} & \phantom{00.0\gain{}} & \phantom{0.000\gain{}} & \phantom{0.000\gain{}}\\
  &  $+$ Retry  & \phantom{00.0\gain{}} & \phantom{00.0\gain{}} & \phantom{00.0\gain{}} & \phantom{00.0\gain{}} & \phantom{00.0\gain{}} & \phantom{00.0\gain{}} & \phantom{0.000\gain{}} & \phantom{0.000\gain{}}\\
\rowcolor{HTblue}\cellcolor{white}\multirow{-6}{*}{\rotatebox{90}{\shortstack{\bfseries Qwen3.5\\\bfseries 9B}}}  &  $+$ \textbf{HintTrees}  & \phantom{00.0\gain{}} & \phantom{00.0\gain{}} & \phantom{00.0\gain{}} & \phantom{00.0\gain{}} & \phantom{00.0\gain{}} & \phantom{00.0\gain{}} & \phantom{0.000\gain{}} & \phantom{0.000\gain{}}\\
\midrule
  &  Base  & \phantom{00.0\gain{}} & \phantom{00.0\gain{}} & \phantom{00.0\gain{}} & \phantom{00.0\gain{}} & \phantom{00.0\gain{}} & \phantom{00.0\gain{}} & \phantom{0.000\gain{}} & \phantom{0.000\gain{}}\\
  &  $+$ GRPO  & \phantom{00.0\gain{}} & \phantom{00.0\gain{}} & \phantom{00.0\gain{}} & \phantom{00.0\gain{}} & \phantom{00.0\gain{}} & \phantom{00.0\gain{}} & \phantom{0.000\gain{}} & \phantom{0.000\gain{}}\\
  &  $+$ DAPO  & \phantom{00.0\gain{}} & \phantom{00.0\gain{}} & \phantom{00.0\gain{}} & \phantom{00.0\gain{}}\makebox[0pt][c]{\color{linegray}\sffamily\bfseries \large PRE-RELEASE \enspace / \enspace RESULTS COMING SOON} & \phantom{00.0\gain{}} & \phantom{00.0\gain{}} & \phantom{0.000\gain{}} & \phantom{0.000\gain{}}\\
  &  $+$ Tree-GRPO  & \phantom{00.0\gain{}} & \phantom{00.0\gain{}} & \phantom{00.0\gain{}} & \phantom{00.0\gain{}} & \phantom{00.0\gain{}} & \phantom{00.0\gain{}} & \phantom{0.000\gain{}} & \phantom{0.000\gain{}}\\
  &  $+$ Retry  & \phantom{00.0\gain{}} & \phantom{00.0\gain{}} & \phantom{00.0\gain{}} & \phantom{00.0\gain{}} & \phantom{00.0\gain{}} & \phantom{00.0\gain{}} & \phantom{0.000\gain{}} & \phantom{0.000\gain{}}\\
\rowcolor{HTblue}\cellcolor{white}\multirow{-6}{*}{\rotatebox{90}{\shortstack{\bfseries Qwen3.6\\\bfseries 35B-A3B}}}  &  $+$ \textbf{HintTrees}  & \phantom{00.0\gain{}} & \phantom{00.0\gain{}} & \phantom{00.0\gain{}} & \phantom{00.0\gain{}} & \phantom{00.0\gain{}} & \phantom{00.0\gain{}} & \phantom{0.000\gain{}} & \phantom{0.000\gain{}}\\
\midrule
  &  Base  & \phantom{00.0\gain{}} & \phantom{00.0\gain{}} & \phantom{00.0\gain{}} & \phantom{00.0\gain{}} & \phantom{00.0\gain{}} & \phantom{00.0\gain{}} & \phantom{0.000\gain{}} & \phantom{0.000\gain{}}\\
  &  $+$ GRPO  & \phantom{00.0\gain{}} & \phantom{00.0\gain{}} & \phantom{00.0\gain{}} & \phantom{00.0\gain{}} & \phantom{00.0\gain{}} & \phantom{00.0\gain{}} & \phantom{0.000\gain{}} & \phantom{0.000\gain{}}\\
  &  $+$ DAPO  & \phantom{00.0\gain{}} & \phantom{00.0\gain{}} & \phantom{00.0\gain{}} & \phantom{00.0\gain{}}\makebox[0pt][c]{\color{linegray}\sffamily\bfseries \large PRE-RELEASE \enspace / \enspace RESULTS COMING SOON} & \phantom{00.0\gain{}} & \phantom{00.0\gain{}} & \phantom{0.000\gain{}} & \phantom{0.000\gain{}}\\
  &  $+$ Tree-GRPO  & \phantom{00.0\gain{}} & \phantom{00.0\gain{}} & \phantom{00.0\gain{}} & \phantom{00.0\gain{}} & \phantom{00.0\gain{}} & \phantom{00.0\gain{}} & \phantom{0.000\gain{}} & \phantom{0.000\gain{}}\\
  &  $+$ Retry  & \phantom{00.0\gain{}} & \phantom{00.0\gain{}} & \phantom{00.0\gain{}} & \phantom{00.0\gain{}} & \phantom{00.0\gain{}} & \phantom{00.0\gain{}} & \phantom{0.000\gain{}} & \phantom{0.000\gain{}}\\
\rowcolor{HTblue}\cellcolor{white}\multirow{-6}{*}{\rotatebox{90}{\shortstack{\bfseries Qwen4\\\bfseries 27B}}}  &  $+$ \textbf{HintTrees}  & \phantom{00.0\gain{}} & \phantom{00.0\gain{}} & \phantom{00.0\gain{}} & \phantom{00.0\gain{}} & \phantom{00.0\gain{}} & \phantom{00.0\gain{}} & \phantom{0.000\gain{}} & \phantom{0.000\gain{}}\\
\midrule
  &  Base  & \phantom{00.0\gain{}} & \phantom{00.0\gain{}} & \phantom{00.0\gain{}} & \phantom{00.0\gain{}} & \phantom{00.0\gain{}} & \phantom{00.0\gain{}} & \phantom{0.000\gain{}} & \phantom{0.000\gain{}}\\
  &  $+$ GRPO  & \phantom{00.0\gain{}} & \phantom{00.0\gain{}} & \phantom{00.0\gain{}} & \phantom{00.0\gain{}} & \phantom{00.0\gain{}} & \phantom{00.0\gain{}} & \phantom{0.000\gain{}} & \phantom{0.000\gain{}}\\
  &  $+$ DAPO  & \phantom{00.0\gain{}} & \phantom{00.0\gain{}} & \phantom{00.0\gain{}} & \phantom{00.0\gain{}}\makebox[0pt][c]{\color{linegray}\sffamily\bfseries \large PRE-RELEASE \enspace / \enspace RESULTS COMING SOON} & \phantom{00.0\gain{}} & \phantom{00.0\gain{}} & \phantom{0.000\gain{}} & \phantom{0.000\gain{}}\\
  &  $+$ Tree-GRPO  & \phantom{00.0\gain{}} & \phantom{00.0\gain{}} & \phantom{00.0\gain{}} & \phantom{00.0\gain{}} & \phantom{00.0\gain{}} & \phantom{00.0\gain{}} & \phantom{0.000\gain{}} & \phantom{0.000\gain{}}\\
  &  $+$ Retry  & \phantom{00.0\gain{}} & \phantom{00.0\gain{}} & \phantom{00.0\gain{}} & \phantom{00.0\gain{}} & \phantom{00.0\gain{}} & \phantom{00.0\gain{}} & \phantom{0.000\gain{}} & \phantom{0.000\gain{}}\\
\rowcolor{HTblue}\cellcolor{white}\multirow{-6}{*}{\rotatebox{90}{\shortstack{\bfseries Qwen4\\\bfseries 35B-A3B}}}  &  $+$ \textbf{HintTrees}  & \phantom{00.0\gain{}} & \phantom{00.0\gain{}} & \phantom{00.0\gain{}} & \phantom{00.0\gain{}} & \phantom{00.0\gain{}} & \phantom{00.0\gain{}} & \phantom{0.000\gain{}} & \phantom{0.000\gain{}}\\
\midrule
  &  Base  & \phantom{00.0\gain{}} & \phantom{00.0\gain{}} & \phantom{00.0\gain{}} & \phantom{00.0\gain{}} & \phantom{00.0\gain{}} & \phantom{00.0\gain{}} & \phantom{0.000\gain{}} & \phantom{0.000\gain{}}\\
  &  $+$ GRPO  & \phantom{00.0\gain{}} & \phantom{00.0\gain{}} & \phantom{00.0\gain{}} & \phantom{00.0\gain{}} & \phantom{00.0\gain{}} & \phantom{00.0\gain{}} & \phantom{0.000\gain{}} & \phantom{0.000\gain{}}\\
  &  $+$ DAPO  & \phantom{00.0\gain{}} & \phantom{00.0\gain{}} & \phantom{00.0\gain{}} & \phantom{00.0\gain{}}\makebox[0pt][c]{\color{linegray}\sffamily\bfseries \large PRE-RELEASE \enspace / \enspace RESULTS COMING SOON} & \phantom{00.0\gain{}} & \phantom{00.0\gain{}} & \phantom{0.000\gain{}} & \phantom{0.000\gain{}}\\
  &  $+$ Tree-GRPO  & \phantom{00.0\gain{}} & \phantom{00.0\gain{}} & \phantom{00.0\gain{}} & \phantom{00.0\gain{}} & \phantom{00.0\gain{}} & \phantom{00.0\gain{}} & \phantom{0.000\gain{}} & \phantom{0.000\gain{}}\\
  &  $+$ Retry  & \phantom{00.0\gain{}} & \phantom{00.0\gain{}} & \phantom{00.0\gain{}} & \phantom{00.0\gain{}} & \phantom{00.0\gain{}} & \phantom{00.0\gain{}} & \phantom{0.000\gain{}} & \phantom{0.000\gain{}}\\
\rowcolor{HTblue}\cellcolor{white}\multirow{-6}{*}{\rotatebox{90}{\shortstack{\bfseries Qwen3.5\\\bfseries 122B-A10B}}}  &  $+$ \textbf{HintTrees}  & \phantom{00.0\gain{}} & \phantom{00.0\gain{}} & \phantom{00.0\gain{}} & \phantom{00.0\gain{}} & \phantom{00.0\gain{}} & \phantom{00.0\gain{}} & \phantom{0.000\gain{}} & \phantom{0.000\gain{}}\\
\bottomrule
\end{tabular}}
\end{table*}

\subsection{One policy update on both trees}\label{sec:execution}\label{sec:joint}
Let $\mathcal G_q$ contain all execution paths for task $q$ and $\mathcal T_\ell$ the paths descending from the same initial trajectory as $\ell$. Following \citet{ji2026treegrpo}, an execution path receives the sum of the standardized returns in these groups. A guidance path receives the leaf advantage on its shared prefix and the residual on its hint. For path $o$ and token $t$ we obtain
\begin{equation}
\A_{o,t}=
\begin{cases}
 Z_{\mathcal G_q}(\ell)+Z_{\mathcal T_\ell}(\ell)
      &\text{execution path }\ell,\\
 B_{ij} & t\text{ in }(c_i,p_i),\\
 B_{ij}-\bar B_i & t\text{ in }h_{ij}.
\end{cases}
\label{eq:agent}
\end{equation}

\paragraph{Equal token weights.}
Let $\mathcal I$ index all valid action token occurrences on both trees in the batch. Each retained copy of a prefix token has its own index. Write $\rho_{o,t}$ for the ratio of the token probabilities under $\pi_\theta$ and $\old$ in the same context and $\tilde\rho_{o,t}$ for its value clipped to $[1-\epsilon,1+\epsilon]$. We minimize the clipped surrogate \citep{schulman2017ppo}
\begin{equation}
 \mathcal L(\theta)=-\frac{1}{|\mathcal I|}
 \sum_{(o,t)\in\mathcal I}
 \min\!\left\{\rho_{o,t}\A_{o,t},\tilde\rho_{o,t}\A_{o,t}\right\}.
 \label{eq:loss}
\end{equation}
Every valid token carries weight $1/|\mathcal I|$. A tree with $n$ valid tokens accounts for $n/|\mathcal I|$ of the averaging weight. The policy samples both trees again after each update and acts unaided at evaluation.

\paragraph{Credit on a shared history.}
At the sampling policy, clipping is inactive. Copies of the same action in the same context have identical scores. Factoring out the score and the common token weight gives the coefficients in the ascent direction
\[
 \underbrace{\sum_{j=1}^M B_{ij}=M\bar B_i}_{\text{guidance prefix}}
 \qquad
 \underbrace{\sum_{\ell\in\mathcal D} \A_\ell}_{\text{execution prefix}},
\]
where $\mathcal D$ indexes descendant execution paths and $\A_\ell$ is the first line of \cref{eq:agent}. On the common trunk, $\mathcal D$ spans a full tree and the intra-tree terms sum to zero. Beyond a fork, the remaining subset can have a nonzero sum. \Cref{app:example} shows how a change in control outcomes affects both trees. Clipping applies to each occurrence separately throughout optimization.

\section{Experiments}
\label{sec:evaluation}

\textit{Pre-release.} Evaluation of the shared-prefix sampler is pending. Results will appear in the marked tables and learning curves.

\subsection{Experimental setup}

\paragraph{Datasets.}
We propose to train on SWE-smith \citep{yang2025swesmith} and evaluate on a held-out split and SWE-bench Verified \citep{jimenez2024swebench}. The split precedes screening by training success counts. The transfer suite covers legal analysis, tax calculation, biomedical computation, quantitative trading code and mathematical reasoning.

\paragraph{Baselines.}
Base denotes the initial checkpoint. GRPO samples independent trajectories \citep{shao2024deepseekmath}. DAPO dynamically selects groups with informative rewards \citep{yu2025dapo}. Tree-GRPO samples unguided continuations and normalizes rewards within and across trees \citep{ji2026treegrpo}. Retry follows the HintTrees position selection rule, samples $M+1$ unguided paths per site and optimizes execution alone.

\paragraph{Models and training.}
The comparison spans Qwen3.5-9B, Qwen3.6-35B-A3B, Qwen4-27B, Qwen4-35B-A3B and Qwen3.5-122B-A10B. Qwen4-27B denotes a planned configuration. Each comparison fixes the initial checkpoint, tool interface, stopping rule and verifier. The default setting uses $G=8$, $b=2$ and $K=M=2$. Eligible failures have at least two restorable positions. Ablations use Qwen3.5-9B (\cref{app:impl}).

\paragraph{Metrics.}
Evaluation excludes review and hint generation. SWE-smith pass@1 averages the fraction of successful attempts per task. Pass@4 measures the fraction of tasks solved at least once in four attempts. SWE-bench Verified uses the fraction of issues resolved in one attempt. Paired comparisons resample complete tasks and account for variation across training seeds.

\subsection{Main comparisons}
\paragraph{Software repair.}
\Cref{tab:main} compares six training conditions for five initial policies. Subscripts denote relative changes from GRPO, $100(s/s_{\rm GRPO}-1)$, except in finance, where they denote absolute changes in Rank IC. To summarize performance across methods, we subtract the highest baseline score in each model block from the HintTrees score separately for each benchmark and metric.

The primary comparison concerns the probability of resolving an issue in one attempt. The four-attempt evaluation measures the additional coverage obtained by independent sampling.

The Retry comparison controls for the rule used to select intervention positions. The realized positions can differ as the policies diverge during training.

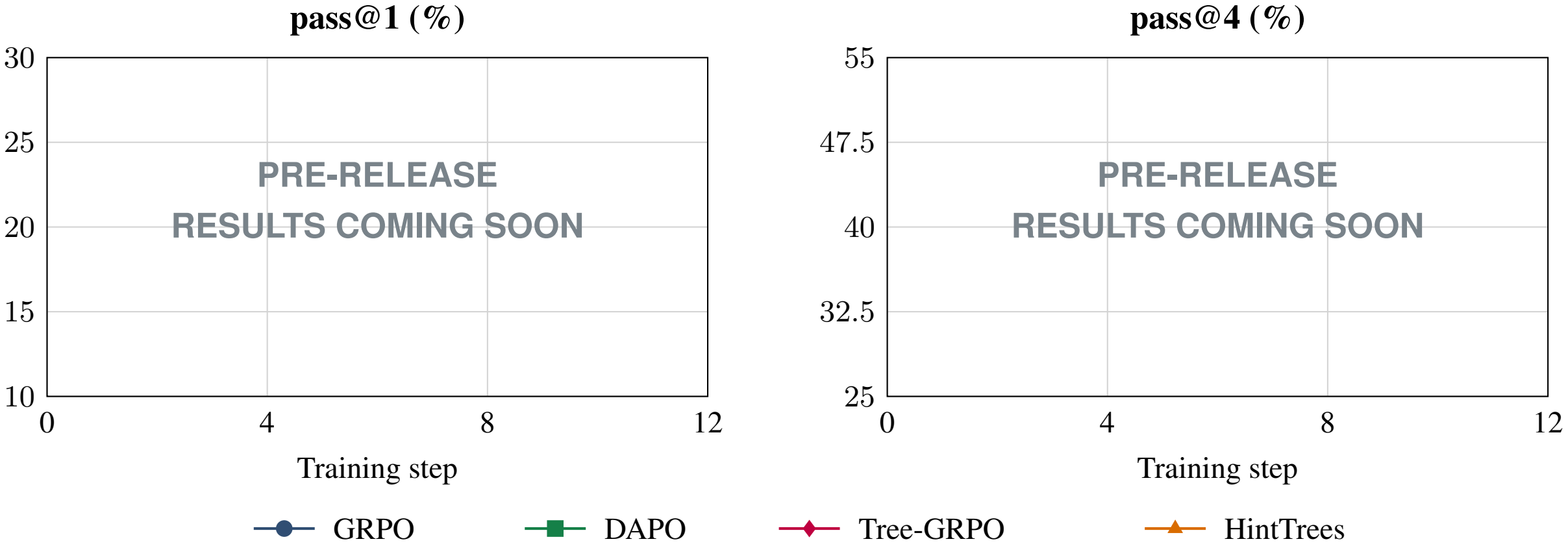
\begin{figure*}[t]
\centering
\resizebox{.94\textwidth}{!}{\begin{tikzpicture}[x=1pt,y=1pt,font=\small]
\foreach \offset/\metric in {
0/1,248/4}{
\begin{scope}[shift={(\offset,0)}]
\ifnum\metric=1 \def\lo{10}\def\sc{5}\def\inc{5}\else \def\lo{25}\def\sc{3.33333}\def\inc{7.5}\fi
\foreach \k in {0,...,4}{
\draw[black!17] (0,25*\k)--(195,25*\k);
\pgfmathsetmacro{\tickval}{\lo+\k*\inc}
\node[left] at (0,25*\k){\pgfmathprintnumber{\tickval}};}
\foreach \step in {0,4,8,12}{
\draw[black!17] (16.25*\step,0)--(16.25*\step,100);
\node[below] at (16.25*\step,-1){\step};}
\draw (0,0) rectangle (195,100);
\node[align=center,linegray,font=\bfseries\sffamily] at (97.5,58){PRE-RELEASE\\[3pt]RESULTS COMING SOON};
\node at (97.5,-22){Training step};
\node[font=\bfseries] at (97.5,111){pass@\metric\ (\%)};
\end{scope}}
\foreach \pos/\clr/\sym/\name in {61/nav/*/GRPO,141/win/square*/DAPO,216/purple/diamond*/Tree-GRPO,324/orange!85!black/triangle*/HintTrees}{
\draw[\clr,thick] (\pos,-39)--(\pos+18,-39);
\draw[\clr] plot[mark=\sym,mark size=2.25pt] coordinates {(\pos+9,-39)};
\node[right] at (\pos+20,-39){\name};}
\end{tikzpicture}}
\caption{\textbf{Training curves.} SWE-smith pass rates for Qwen3.5-9B under four alternative training methods. Pre-release. Evaluation is pending.}
\label{fig:curves}
\end{figure*}

\paragraph{Legal.}
For legal document tasks, we propose Harvey LAB \citep{harvey2025lab} with a fixed rubric and a judge blinded to the training method. The judge scores the final document on a normalized 0--100 scale.

\paragraph{Tax.} A separate tax calculation task uses a dated rule set and checks the numerical result against a reference calculation. Versioning the rules keeps the evidence available to the agent fixed across retries.

\paragraph{Medical.}
The proposed biomedical evaluation uses the MedCalcBench tasks in MedAgentGym \citep{medagentgym2025}. These tasks test the execution of calculations from supplied inputs.

\begin{table}[t]
\centering
\caption{\textbf{Pre-release. Qwen3.5-9B.} SWE-smith pass rates (\%) and differences from HintTrees in percentage points.}
\label{tab:ab}
\footnotesize\setlength{\tabcolsep}{3.3pt}
\resizebox{\columnwidth}{!}{\begin{tabular}{lrrrr}
\toprule
Variant & pass@1 & $\Delta_1$ & pass@4 & $\Delta_4$\\
\midrule
\rowcolor{HTblue}\textbf{HintTrees}  & \phantom{00.0} & \phantom{$+0.0$} & \phantom{00.0} & \phantom{$+0.0$}\\
\multicolumn{5}{c}{\textit{Sampling and token masks}}\\
Context-only hint copy  & \phantom{00.0} & \phantom{$+0.0$} & \phantom{00.0} & \phantom{$+0.0$}\\
Trigger $1$--$3$  & \phantom{00.0} & \phantom{$+0.0$} & \phantom{00.0} & \phantom{$+0.0$}\\
$K=1$  & \phantom{00.0} & \phantom{$+0.0$} & \phantom{00.0} & \phantom{$+0.0$}\\
$K=4$  & \phantom{00.0} & \phantom{$+0.0$}\makebox[0pt][c]{\color{linegray}\sffamily\bfseries \scriptsize PRE-RELEASE} & \phantom{00.0} & \phantom{$+0.0$}\\
$M=1$  & \phantom{00.0} & \phantom{$+0.0$} & \phantom{00.0} & \phantom{$+0.0$}\\
$M=4$  & \phantom{00.0} & \phantom{$+0.0$} & \phantom{00.0} & \phantom{$+0.0$}\\
\midrule
\multicolumn{5}{c}{\textit{Review supervision}}\\
Raw guided return  & \phantom{00.0} & \phantom{$+0.0$} & \phantom{00.0} & \phantom{$+0.0$}\\
Mask prefix tokens  & \phantom{00.0} & \phantom{$+0.0$} & \phantom{00.0} & \phantom{$+0.0$}\\
Mask hint tokens  & \phantom{00.0} & \phantom{$+0.0$}\makebox[0pt][c]{\color{linegray}\sffamily\bfseries \scriptsize PRE-RELEASE} & \phantom{00.0} & \phantom{$+0.0$}\\
Mask guidance tokens  & \phantom{00.0} & \phantom{$+0.0$} & \phantom{00.0} & \phantom{$+0.0$}\\
Random positions  & \phantom{00.0} & \phantom{$+0.0$} & \phantom{00.0} & \phantom{$+0.0$}\\
\bottomrule
\end{tabular}}
\end{table}

\paragraph{Finance.}
The financial tasks require the agent to implement an equity ranking signal in executable code. The two markets comprise CSI 300 constituents and a separate universe of U.S. equities. For each date $t$, the program maps data available by the decision time to scores $z_{a,t}$ for eligible securities $a$. The evaluator computes the cross-sectional rank information coefficient (Rank IC)
\[
\mathrm{Rank\,IC}_t=\rho_{\mathrm{S}}\big((z_{a,t})_a,(R_{a,t\to t+H})_a\big),
\]
where $\rho_{\mathrm{S}}$ denotes Spearman correlation and $R_{a,t\to t+H}$ is the forward return over a prespecified horizon $H$. The market score is the time average over held-out dates for each market. Point-in-time membership, the investment universe, the horizon and the treatment of missing values are fixed before evaluation. Chronological splits separate signal development from evaluation, with overlapping forward labels excluded at split boundaries. Code validity and coverage are separate endpoints. Rank IC is a continuous evaluation metric. The binary training verifier remains specific to software repair. Each market requires a separate uncertainty estimate over test dates.
\paragraph{Mathematical reasoning.}
A separate transfer evaluation measures accuracy on MATH-500, AIME 2025, AMC 2023, Omni-MATH and OlympiadBench \citep{hendrycks2021math,lightman2024math500,omnimath2024,olympiadbench2024}. The evaluator applies the same answer extraction and symbolic equivalence rules across checkpoints. \Cref{tab:math} compares accuracy on each benchmark. The five-benchmark mean measures retention after software training.

\subsection{Quantitative analysis}

\paragraph{Training budget.}
Each expansion adds $K(M+1)$ execution paths and $KM$ guidance trajectories. The latter share $K$ generated prefixes. A continuation reuses earlier tool interactions, whereas a review processes both histories. Comparisons at fixed cumulative generation budgets include review tokens. Input tokens, tool calls, accelerator time and elapsed time are recorded separately.
\Cref{fig:curves} compares learning curves at equal update counts. The horizontal axis measures optimization steps. The budget comparison requires the cumulative cost at each checkpoint.

\paragraph{Sampling and loss ablations.}
\Cref{tab:ab} isolates the contributions of intervention sampling and guidance supervision. Varying $K$ or $M$ changes the sampling budget and the available contrasts. At $K=1$ the prefix mean vanishes. At $M=1$ the content residual vanishes. The token masks preserve the sampled paths. Random positions control for learned selection.

\paragraph{Credit assignment.}
We compare the proposed update with a trajectory-level variant that assigns $B_{ij}$ to every guidance token. We compare the two score estimates on identical paths before training the variants independently. We report the empirical scale of each decision term alongside the prediction in \cref{eq:score}. A second variant replaces $R^H_{ij}$ with $r_{ij}$ while retaining all execution paths. Token masks isolate the contributions of the prefix, the hint and the full guidance trajectory. A further ablation masks the rationale when sampling the hint, retaining the review and the selected position.

\paragraph{Control variance.}
At fixed reviews and guided outcomes, we resample only the unguided branches. We compare independent retries, a shared retry and a shared mean of the same bank of retries. For each prefix we estimate the variance of the mean gain and of each content residual. We also report the dispersion of the content gradient before token normalization. This separates the effect of sharing controls from the cost of collecting them.

\paragraph{Co-evolution.}
A changing executor changes the distribution of failures available for review. We therefore propose a second evaluation on a fixed set of held-out histories and snapshots. Pairing reviewers from successive checkpoints with one frozen executor measures changes in guidance. Pairing one frozen reviewer with successive executors measures changes in the ability to act on a hint. Each pair requires fresh unguided retries under the same executor. This design controls for changes in the difficulty of states visited during training.

\paragraph{Mechanism diagnostics.}
We report expansion and completion rates by initial success count. A positive centered advantage can accompany a negative gain. We therefore report both quantities and resample entire tasks to preserve dependence among siblings.

\section{Related Work}
\paragraph{Counterfactual credit assignment.}
\citet{mesnard2021cca} distinguish effects under common randomness from conditional average effects. HintTrees restores the observed state and resamples the continuation. Its contrast estimates a conditional average effect.

\paragraph{Outcome supervision for language agents.}
GRPO normalizes terminal rewards over trajectories sampled for the same problem \citep{shao2024deepseekmath}. DAPO changes the distribution of training groups by sampling additional problems when all rewards in a group agree \citep{yu2025dapo}. Groups with few successes retain a nonzero reward variance. HintTrees uses the successful and failed trajectories in these groups to construct comparisons at intermediate states.

\paragraph{Tree search in post-training.}
Branching from intermediate states provides several continuations of a common history. In mathematical reasoning, tree-based methods allocate sampling effort across partial solutions and distribute terminal rewards over shared steps \citep{treerl2025,treeppo2025,treeadv2026}. \citet{wang2026whytree} analyze the resulting variance of thought-level advantages. In retrieval-based question answering, branches can span multiple search actions and observations \citep{ji2026treegrpo}. HintTrees uses the outcomes of matched branches to supervise the policy that selects positions and generates hints.

\paragraph{Guidance from successful solutions.}
POPE conditions exploration on solution prefixes from a privileged source \citep{qu2026pope}. BREAD branches from expert anchors \citep{zhang2025bread}. HiPO reuses the initial steps of a successful sample from the policy itself \citep{hipo2026}. In HintTrees, the policy sees the successful execution during review and writes a hint conditional on a particular state in another trajectory. The resumed agent retains its own prefix, including the observations produced by its earlier tool calls.

\paragraph{Retrospective interventions.}
ReBranch trains a policy to propose a revision location and replacement action from completed histories \citep{deng2026rebranch}. HintFork evaluates a teacher proposal against an unguided continuation at a common prefix \citep{hintfork2026}. HintTrees uses this paired comparison to train the choice \emph{among} intervention states. Sibling comparisons then supervise hint content. Every resumed path also supplies execution credit.

\section{Conclusion}

HintTrees trains an agent to select interventions by their expected improvement over unaided recovery. The same control that determines this improvement cancels when the agent compares alternative hints. Sharing the average of the available retries minimizes control variance for both decisions under \cref{cor:fixed}. Execution and guidance then enter a common token-level update. The proposed evaluation separates changes in unguided execution from changes in the value of guidance at fixed states.

\paragraph{Limitations.}
A review requires a success and a restorable failure. Additional hints leave the control variance of the mean gain unchanged. Longer hints consume execution budget. Gains in unaided performance require empirical evaluation.

\section*{Impact Statement}
A policy trained on terminal outcomes can reinforce errors in the verification procedure. In software repair, passing tests may leave untested requirements unsatisfied. Similar limitations apply to automated assessment of legal documents and biomedical computations. Historical correlations in equity markets also depend on the evaluation period and asset universe. Independent validation remains necessary for consequential applications.

\bibliographystyle{icml2027}
{\raggedright\setlength{\bibsep}{2pt plus 1pt}\bibliography{references}}
\clearpage
\appendix
\onecolumn
\section{A worked example of joint credit assignment}
\label{app:example}

\paragraph{Groups and paths.}
Of eight initial trajectories, one succeeds. The policy reviews that success and one failure. For this example set $K=M=2$ and number the leaves in order of intervention. Paths 1 and 2 receive hints at $p_1$ and path 3 is the unguided retry. Paths 4 and 5 receive hints at $p_2$ and path 6 is the corresponding unguided retry. Path 7 is the original failure. The outcomes in path order are $(1,0,0,1,0,1,0)$. Including the other seven initial paths yields four successes in fourteen paths.

\paragraph{Execution.}
For binary outcomes with mean $\mu$ and group size $n>1$, the sample standard deviation is $\sqrt{n\mu(1-\mu)/(n-1)}$. The successful paths in this tree share both normalization groups. With $\varepsilon=10^{-6}$, \cref{eq:agent} gives
\[
 \A_1=\A_4=\A_6=\frac{1-4/14}{\sqrt{14(4/14)(10/14)/13}+\varepsilon}
 +\frac{1-3/7}{\sqrt{7(3/7)(4/7)/6}+\varepsilon}
 \simeq 2.593.
\]
Setting the reward to zero in both numerators yields $\A_2=\A_3=\A_5=\A_7\simeq-1.411$. The original success contributes only to the inter-tree statistics of these seven paths. At the sampling policy the following sums apply to identical action tokens with equal weights.

\begin{center}
\begin{tabular}{lrrcr}
\toprule
\rowcolor{HTblue}Segment & Successful paths & Failed paths & Sum & Coefficient\\
\midrule
Before $p_1$ & 3 & 4 & $\A_1+\cdots+\A_7$ & $+2.133$\\
Between $p_1$ and $p_2$ & 2 & 2 & $\A_4+\cdots+\A_7$ & $+2.363$\\
Original suffix after $p_2$ & 0 & 1 & $\A_7$ & $-1.411$\\
\bottomrule
\end{tabular}
\end{center}

\paragraph{Guidance.}
The guided mean is $1/2$ for both prefixes. With $(u_1,u_2)=(0,1)$, the four guidance rewards sum to zero. The centered leaf advantages, their means and the content residuals are
\[
\begin{array}{c|c|c|c|c}
\text{Prefix}& (B_{i1},B_{i2})&\bar B_i& \sum_j B_{ij}&(B_{i1}-\bar B_i,B_{i2}-\bar B_i)\\
\hline
(c_1,p_1)&(1,0)&+1/2&+1&(+1/2,-1/2)\\
(c_2,p_2)&(0,-1)&-1/2&-1&(+1/2,-1/2)
\end{array}
\]
The first hint at $p_2$ ties the unguided control. Since the review mean is zero, its leaf advantage is zero. It nevertheless outperforms its sibling and receives positive content credit. The shared reasoning and position tokens have a negative aggregate coefficient.

\paragraph{Exchange of control outcomes.}
Take two prefixes with $p_1$ preceding $p_2$. Hold all other rewards fixed and move one unguided success from $p_1$ to $p_2$. The mean guidance reward is unchanged. Each $B_{1j}$ increases by one and each $B_{2j}$ decreases by one. Content residuals are invariant. In the execution tree, all normalization statistics are fixed. Only the later control traverses the segment between the positions. By \cref{eq:agent}, its success increases the segment coefficient by
\[
(\sigma_{\rm inter}+\varepsilon)^{-1}+(\sigma_{\rm intra}+\varepsilon)^{-1},
\]
where the standard deviations are those of the task and the tree. The common trunk coefficient is unchanged. The table gives both allocations for the example above. A sign change depends on the other rewards.

\begin{table}[h]
\centering
\caption{\textbf{Counterfactual comparison at fixed reward counts.} Both allocations contain four successful paths among fourteen. The two guided rewards at each position are $(1,0)$. Only the assignment of unguided outcomes changes.}
\label{tab:allocation}
\small\setlength{\tabcolsep}{7pt}\renewcommand{\arraystretch}{1.18}
\begin{tabular}{lccccrrr}
\toprule
\multirow{2}{*}{\textbf{Allocation}} & \multicolumn{2}{c}{\textbf{No hint}} & \multicolumn{2}{c}{\textbf{Prefix mean}} & \multicolumn{3}{c}{\textbf{Execution coefficient}}\\
\cmidrule(lr){2-3}\cmidrule(lr){4-5}\cmidrule(lr){6-8}
& $u_1$ & $u_2$ & $\bar B_1$ & $\bar B_2$ & Before $p_1$ & $p_1$ to $p_2$ & After $p_2$\\
\midrule
\rowcolor{HTblue}Original & 0 & 1 & $+0.5$ & $-0.5$ & $+2.133$ & $\textcolor{win}{+2.363}$ & $-1.411$\\
Exchanged & 1 & 0 & $-0.5$ & $+0.5$ & $+2.133$ & $\textcolor{lose}{-1.641}$ & $-1.411$\\
\bottomrule
\end{tabular}
\end{table}

\paragraph{A common control.}
Conditional on the prefix and sampled hints, independent continuations give
$\operatorname{Var}(M^{-1}\sum_j R^H_{ij})=M^{-2}\sum_j\operatorname{Var}(r_{ij})+\operatorname{Var}(u_i)$.
For binary rewards the first term is at most $1/(4M)$. A single control contributes its full variance to the mean gain, whereas it cancels in the content residuals.

\clearpage
\section{Sampling protocol and analysis}
\label{app:impl}
\paragraph{Autoregressive sampling.}
Let $x$ denote the review. Each leaf in the guidance tree has probability
\[
\old(c_i,p_i,h_{ij}\mid x)
=\old(c_i,p_i\mid x)\,\old(h_{ij}\mid x,c_i,p_i).
\]
The first factor is sampled once per prefix. Independent draws from the second factor complete the sibling trajectories. Group membership follows the sampled prefix, even when two rationales select the same execution state. Each prefix has its own unguided retry.

\paragraph{State restoration.}
An eligible reply contains a tool call with a recoverable prefix. We cut immediately before the closing reasoning delimiter, falling back to the start of the tool call if the delimiter is absent. The prefix contains the original token identifiers, action mask and stored log probabilities. A separate environment instance restores the file state preceding the call, including deletions. For the initial state, the environment resets to the task instance. The agent then continues the same assistant turn. It executes the newly sampled call in the restored environment, so the observation from the interrupted call is absent from that branch.

\paragraph{Information available to the policy.}
The review contains the task, the two histories and the identifiers of restorable calls. Long histories retain the beginning and end of long messages. The policy generates a rationale followed by an identifier. Every sibling conditions on these exact tokens. The restored executor sees its own history and the inserted hint. The successful reference and the review rationale remain confined to the guidance tree.

\paragraph{Credit on copied tokens.}
A hint generated on a guidance path is conditioned on the review and the shared prefix. Its inserted copy on the execution path has a different context. The reference setup includes this copy in the execution surrogate when the old policy probabilities are available under that context. Otherwise the copy serves as context only. The calculation in \cref{eq:agent,eq:loss} applies to the identical action tokens before insertion. The matched effect in \cref{eq:delta} concerns the rewards of the resulting continuations.

\begin{table}[h]
\centering
\caption{Planned configuration for software repair. The rollout token budget includes the inserted hint.}
\begin{tabular}{lr@{\hspace{2em}}lr}
\toprule
\rowcolor{HTblue}\textbf{Sampling} & \textbf{Value} & \textbf{Optimization} & \textbf{Value}\\
\midrule
Initial paths per task & 8 & Tasks per batch & 8\\
Guidance prefixes & 2 & Learning rate & $10^{-6}$\\
Hints per prefix & 2 & Success threshold $b$ & 2\\
Review input limit & 16,384 & KL coefficient & 0\\
Hint token limit & 96 & Clip threshold & 0.2\\
Tokens per model call & 8,192 & Prefill token limit & 8,192\\
Response token limit & 114,688 & Concurrent environments per task & 4\\
\bottomrule
\end{tabular}
\end{table}

\paragraph{Token counting.}
For each guidance leaf let $b_i$ and $l_{ij}$ be the numbers of valid prefix and hint tokens. Let $n_\ell$ count the valid tokens of execution path $\ell$. A task with a review contributes
\[
 \sum_{\ell\in\mathcal G_q} n_\ell+\sum_{i=1}^K\left(Mb_i+\sum_{j=1}^M l_{ij}\right)
\]
indices to $\mathcal I$. An unexpanded task contributes only its execution tokens. We exclude prompts, tool observations and padding. The denominator in \cref{eq:loss} sums these counts over the batch. A duplicated action contributes once per retained path. When the batch is partitioned, the partial token sums share the denominator of the full batch.

\clearpage
\section{Properties of the guidance estimator}
\label{app:analysis}
\paragraph{The score of a complete guidance trajectory.}
Fix the review and the execution policy. By the autoregressive factorization in \cref{app:impl}, the guidance score is $S_i+S_{ij}$. A per-token sum at the sampling policy gives exactly the corresponding sequence scores. Consequently the guidance contribution to the ascent direction, before the common token divisor, is
\[
 \sum_{i=1}^K\sum_{j=1}^M
 \left\{S_i B_{ij}+S_{ij}(B_{ij}-\bar B_i)\right\}
 =
 \sum_{i=1}^K \left\{ M S_i\bar B_i+
 \sum_{j=1}^M S_{ij}(r_{ij}-\bar r_i)\right\}.
\]
The execution contribution uses the same divisor. For random trajectory lengths the divisor can depend on the sampled actions. The expectations in \cref{eq:score} describe the numerator. They also hold up to a constant for a deterministic token count.

\paragraph{Conditional expectations of the advantages.}
Write $D_i$ for the mean of $\Delta(p_i,h)$ over hints drawn from $(c_i,p_i)$, and $D$ for its expectation over prefixes. In the absence of outcome-dependent filtering,
\[
 \E[\bar B_i\mid c_i,p_i]=\frac{K-1}{K}(D_i-D),\qquad
 \E[B_{ij}-\bar B_i\mid c_i,p_i,h_{ij}]
 =\frac{M-1}{M}\big(\Delta(p_i,h_{ij})-D_i\big).
\]
Indeed, conditional on the prefix, the review mean has expectation $(D_i+(K-1)D)/K$. Conditional on the hint as well, the sibling mean of the matched returns has expectation $(\Delta(p_i,h_{ij})+(M-1)D_i)/M$. Subtracting gives the two identities.

\paragraph{Variance of the content gradient.}
Condition as in \cref{thm:variance}. Fix a direction in parameter space and let $s_j$ be the projection of $S_{ij}$ onto that direction. Let $\bar s$ be the sibling mean of these projections. With independent controls the projected content gradient at prefix $i$ is
\[
 \sum_j s_j C_{ij}
 =\sum_j s_j(r_{ij}-\bar r_i)-\sum_j(s_j-\bar s)u_{ij}.
\]
A shared control cancels from the last sum. Independent controls contribute conditional variance $v_i\sum_j(s_j-\bar s)^2$. The conditional mean is identical for both estimators. By total variance, the unconditional reduction in this projected gradient variance equals the expectation of that quantity. This comparison concerns the content gradient before the batch divisor. The prefix and execution terms also depend on the controls.

\paragraph{Allocation at a fixed control budget.}
A separate issue is how to use a fixed number of controls. At prefix $i$ let $u_{i1},\ldots,u_{iL}$ be $L$ independent retries with common variance $v_i$. A linear control for hint $j$ uses deterministic weights $w_{jl}$ summing to one over $l$. Write $\bar w_l=M^{-1}\sum_j w_{jl}$. The control contributions to the conditional variances of the mean matched return and of the $j$th residual are, respectively,
\[
 v_i\sum_{l=1}^L\bar w_l^2\ \geq\ \frac{v_i}{L},
 \qquad
 v_i\sum_{l=1}^L(w_{jl}-\bar w_l)^2\ \geq\ 0 .
\]
The first inequality follows from Cauchy--Schwarz. Sharing the average of all $L$ controls across all hints attains both bounds simultaneously. For $v_i>0$, equality for the mean and every residual requires $w_{jl}=1/L$ for all $j,l$. Thus the uniform shared average is the unique simultaneous minimizer in this class. \Cref{alg:train} uses the special case of one retry per prefix.

\paragraph{Trunk credit in the execution tree.}
For a tree $\mathcal T$ with group mean $\bar r_{\mathcal T}$, the intra-tree terms vanish on summation. The standardized task returns in \cref{eq:agent} give
\[
 \sum_{\ell\in\mathcal T}\A_\ell=
 \frac{|\mathcal T|(\bar r_{\mathcal T}-\bar r_{\mathcal G_q})}
 {\operatorname{std}_{j\in\mathcal G_q}r_j+\varepsilon}.
\]
Thus the sign of the common coefficient depends on the difference between the tree and task success rates.

\clearpage\section{Mathematical reasoning across model families}
\label{app:math}
\begin{table}[h]
\centering
\caption{\textbf{Pre-release.} Accuracy (\%) on five mathematics benchmarks following software training. Each benchmark has equal weight in the mean. The subscript denotes relative change from the mean for GRPO with the same initialization. Bold denotes column maxima within each model, including ties.}
\label{tab:math}
\small\setlength{\tabcolsep}{10pt}\renewcommand{\arraystretch}{1.06}
\resizebox{\textwidth}{!}{\begin{tabular}{c|lrrrrrr}
\toprule
\multicolumn{2}{c}{\multirow{2}{*}{\textbf{Method}}} & \multicolumn{3}{c}{\textbf{Competition mathematics}} &\multicolumn{2}{c}{\textbf{Olympiad problems}}&\textbf{Overall}\\
\cmidrule(lr){3-5}\cmidrule(lr){6-7}\cmidrule(lr){8-8}
\multicolumn{2}{c}{} & MATH-500 & AIME 2025 & AMC 2023 & Omni-MATH & OlympiadBench & Mean/$\Delta_{\rm rel}$\\
\midrule
  &  Base  & \phantom{00.0} & \phantom{00.0} & \phantom{00.0} & \phantom{00.0} & \phantom{00.0} & \phantom{00.00\gain{}}\\
  &  $+$ GRPO  & \phantom{00.0} & \phantom{00.0} & \phantom{00.0} & \phantom{00.0} & \phantom{00.0} & \phantom{00.00\gain{}}\\
  &  $+$ DAPO  & \phantom{00.0} & \phantom{00.0} & \phantom{00.0} & \phantom{00.0}\makebox[0pt][c]{\color{linegray}\sffamily\bfseries \large PRE-RELEASE \enspace / \enspace RESULTS COMING SOON} & \phantom{00.0} & \phantom{00.00\gain{}}\\
  &  $+$ Tree-GRPO  & \phantom{00.0} & \phantom{00.0} & \phantom{00.0} & \phantom{00.0} & \phantom{00.0} & \phantom{00.00\gain{}}\\
  &  $+$ Retry  & \phantom{00.0} & \phantom{00.0} & \phantom{00.0} & \phantom{00.0} & \phantom{00.0} & \phantom{00.00\gain{}}\\
\rowcolor{HTblue}\cellcolor{white}\multirow{-6}{*}{\rotatebox{90}{\shortstack{\bfseries Qwen3.5\\\bfseries 9B}}}  &  $+$ \textbf{HintTrees}  & \phantom{00.0} & \phantom{00.0} & \phantom{00.0} & \phantom{00.0} & \phantom{00.0} & \phantom{00.00\gain{}}\\
\midrule
  &  Base  & \phantom{00.0} & \phantom{00.0} & \phantom{00.0} & \phantom{00.0} & \phantom{00.0} & \phantom{00.00\gain{}}\\
  &  $+$ GRPO  & \phantom{00.0} & \phantom{00.0} & \phantom{00.0} & \phantom{00.0} & \phantom{00.0} & \phantom{00.00\gain{}}\\
  &  $+$ DAPO  & \phantom{00.0} & \phantom{00.0} & \phantom{00.0} & \phantom{00.0}\makebox[0pt][c]{\color{linegray}\sffamily\bfseries \large PRE-RELEASE \enspace / \enspace RESULTS COMING SOON} & \phantom{00.0} & \phantom{00.00\gain{}}\\
  &  $+$ Tree-GRPO  & \phantom{00.0} & \phantom{00.0} & \phantom{00.0} & \phantom{00.0} & \phantom{00.0} & \phantom{00.00\gain{}}\\
  &  $+$ Retry  & \phantom{00.0} & \phantom{00.0} & \phantom{00.0} & \phantom{00.0} & \phantom{00.0} & \phantom{00.00\gain{}}\\
\rowcolor{HTblue}\cellcolor{white}\multirow{-6}{*}{\rotatebox{90}{\shortstack{\bfseries Qwen3.6\\\bfseries 35B-A3B}}}  &  $+$ \textbf{HintTrees}  & \phantom{00.0} & \phantom{00.0} & \phantom{00.0} & \phantom{00.0} & \phantom{00.0} & \phantom{00.00\gain{}}\\
\midrule
  &  Base  & \phantom{00.0} & \phantom{00.0} & \phantom{00.0} & \phantom{00.0} & \phantom{00.0} & \phantom{00.00\gain{}}\\
  &  $+$ GRPO  & \phantom{00.0} & \phantom{00.0} & \phantom{00.0} & \phantom{00.0} & \phantom{00.0} & \phantom{00.00\gain{}}\\
  &  $+$ DAPO  & \phantom{00.0} & \phantom{00.0} & \phantom{00.0} & \phantom{00.0}\makebox[0pt][c]{\color{linegray}\sffamily\bfseries \large PRE-RELEASE \enspace / \enspace RESULTS COMING SOON} & \phantom{00.0} & \phantom{00.00\gain{}}\\
  &  $+$ Tree-GRPO  & \phantom{00.0} & \phantom{00.0} & \phantom{00.0} & \phantom{00.0} & \phantom{00.0} & \phantom{00.00\gain{}}\\
  &  $+$ Retry  & \phantom{00.0} & \phantom{00.0} & \phantom{00.0} & \phantom{00.0} & \phantom{00.0} & \phantom{00.00\gain{}}\\
\rowcolor{HTblue}\cellcolor{white}\multirow{-6}{*}{\rotatebox{90}{\shortstack{\bfseries Qwen4\\\bfseries 27B}}}  &  $+$ \textbf{HintTrees}  & \phantom{00.0} & \phantom{00.0} & \phantom{00.0} & \phantom{00.0} & \phantom{00.0} & \phantom{00.00\gain{}}\\
\midrule
  &  Base  & \phantom{00.0} & \phantom{00.0} & \phantom{00.0} & \phantom{00.0} & \phantom{00.0} & \phantom{00.00\gain{}}\\
  &  $+$ GRPO  & \phantom{00.0} & \phantom{00.0} & \phantom{00.0} & \phantom{00.0} & \phantom{00.0} & \phantom{00.00\gain{}}\\
  &  $+$ DAPO  & \phantom{00.0} & \phantom{00.0} & \phantom{00.0} & \phantom{00.0}\makebox[0pt][c]{\color{linegray}\sffamily\bfseries \large PRE-RELEASE \enspace / \enspace RESULTS COMING SOON} & \phantom{00.0} & \phantom{00.00\gain{}}\\
  &  $+$ Tree-GRPO  & \phantom{00.0} & \phantom{00.0} & \phantom{00.0} & \phantom{00.0} & \phantom{00.0} & \phantom{00.00\gain{}}\\
  &  $+$ Retry  & \phantom{00.0} & \phantom{00.0} & \phantom{00.0} & \phantom{00.0} & \phantom{00.0} & \phantom{00.00\gain{}}\\
\rowcolor{HTblue}\cellcolor{white}\multirow{-6}{*}{\rotatebox{90}{\shortstack{\bfseries Qwen4\\\bfseries 35B-A3B}}}  &  $+$ \textbf{HintTrees}  & \phantom{00.0} & \phantom{00.0} & \phantom{00.0} & \phantom{00.0} & \phantom{00.0} & \phantom{00.00\gain{}}\\
\midrule
  &  Base  & \phantom{00.0} & \phantom{00.0} & \phantom{00.0} & \phantom{00.0} & \phantom{00.0} & \phantom{00.00\gain{}}\\
  &  $+$ GRPO  & \phantom{00.0} & \phantom{00.0} & \phantom{00.0} & \phantom{00.0} & \phantom{00.0} & \phantom{00.00\gain{}}\\
  &  $+$ DAPO  & \phantom{00.0} & \phantom{00.0} & \phantom{00.0} & \phantom{00.0}\makebox[0pt][c]{\color{linegray}\sffamily\bfseries \large PRE-RELEASE \enspace / \enspace RESULTS COMING SOON} & \phantom{00.0} & \phantom{00.00\gain{}}\\
  &  $+$ Tree-GRPO  & \phantom{00.0} & \phantom{00.0} & \phantom{00.0} & \phantom{00.0} & \phantom{00.0} & \phantom{00.00\gain{}}\\
  &  $+$ Retry  & \phantom{00.0} & \phantom{00.0} & \phantom{00.0} & \phantom{00.0} & \phantom{00.0} & \phantom{00.00\gain{}}\\
\rowcolor{HTblue}\cellcolor{white}\multirow{-6}{*}{\rotatebox{90}{\shortstack{\bfseries Qwen3.5\\\bfseries 122B-A10B}}}  &  $+$ \textbf{HintTrees}  & \phantom{00.0} & \phantom{00.0} & \phantom{00.0} & \phantom{00.0} & \phantom{00.0} & \phantom{00.00\gain{}}\\
\bottomrule
\end{tabular}}
\end{table}
The mathematics comparison measures retention after software training. Each benchmark contributes equally to the mean, irrespective of its number of questions. The evaluation therefore requires paired scoring of the same questions and identical decoding budgets for all six policies.

\end{document}